\documentclass[journal,twoside,web]{ieeecolor2}
\usepackage{generic}
\usepackage{cite}
\usepackage{amsmath,amssymb,amsfonts}
\usepackage{graphicx}
\usepackage{textcomp}
\usepackage{booktabs}
\usepackage{xcolor}
\usepackage{url}
\usepackage[hidelinks]{hyperref}
\usepackage{orcidlink}

\begin{document}
\raggedbottom
\setcounter{dbltopnumber}{1}
\renewcommand{\dbltopfraction}{0.74}
\bstctlcite{IEEErefStyle}

\title{GraphECG: A Physically Grounded, Electrode-Based Representation for Electrocardiogram Learning}
% Complete the corresponding author's email before submission.
\author{Rayan Ansari\,\orcidlink{0000-0001-6153-7272}, \IEEEmembership{Member, IEEE},
Diya Ramakrishnan\,\orcidlink{0009-0007-0913-1735},
Sabyasachi Bandyopadhyay\,\orcidlink{0009-0003-4825-646X},
Kamal~Eissa\,\orcidlink{0009-0001-5883-5276},
Albert J. Rogers\,\orcidlink{0000-0001-6585-534X},
and Todd P. Coleman\,\orcidlink{0000-0002-2144-2495}, \IEEEmembership{Fellow, IEEE}%
\thanks{R.A., S.B., and A.J.R. are with the Department of Medicine, Cardiovascular Institute, Stanford University, Stanford, CA 94305.}%
\thanks{D. R. is with Saginaw Arts and Sciences Academy, Saginaw, MI 48602, USA.}%
\thanks{K. E. is with the Department of Computer Science, Stanford University, Stanford, CA 94305.}%
\thanks{T. P. C. is with the Department of Bioengineering, Stanford University, Stanford, CA 94305.}%
\thanks{Part of this work was presented at the 2026 IEEE Engineering in Medicine and Biology Conference (EMBC).}%
\endgraf}

\maketitle
\thispagestyle{headings}
\AddToHookNext{shipout/foreground}{%
  \put(0,-213pt){%
    \makebox[\paperwidth]{%
      \parbox{\textwidth}{\centering\footnotesize
        This work has been submitted to the IEEE for possible publication.\par
        Copyright may be transferred without notice, after which this version
        may no longer be accessible.}}}}%

\begin{abstract}
\textit{Objective:} To introduce GraphECG, a physically grounded, electrode-based representation of electrocardiograms (ECGs) for graph neural networks (GNNs) and evaluate its utility for diagnostic learning.
\textit{Methods:} GraphECG represents electrodes as nodes and ECG lead waveforms as directed edges, reflecting the physical definition of a lead as a potential difference. We trained task-specific GNNs on standard 12-lead ECGs and evaluated diagnostic performance across three clinical cohorts and zero-shot generalization to reduced lead configurations. To assess explainability, we quantified each lead's contribution to myocardial infarction predictions by measuring changes in model output upon removal of its edge.
\textit{Results:} GNNs operating on GraphECG achieved competitive diagnostic performance across all three clinical tasks, with 12-lead AUROCs of 0.928, 0.831, and 0.801, respectively. A reduced-width version was similarly competitive. Without retraining, the GraphECG GNN retained 89--98\% of its 12-lead AUROC across tasks on simulated handheld, telemetry, and Holter configurations, including previously unseen reference--electrode pairs. Retention was lowest on the nonstandard smartwatch configuration (80\% for myocardial infarction). For infarct localization, removing individual measurement edges yielded attributions that corresponded more closely to clinically expected lead territories than GNNExplainer (63\% versus 38\% for anteroseptal and 72\% versus 27\% for inferior infarction).
\textit{Conclusion:} GNNs operating on GraphECG exhibited competitive diagnostic performance and zero-shot generalization to unseen lead configurations. Explanations obtained by removing individual measurement edges corresponded with clinically expected lead territories.
\textit{Significance:} GraphECG provides a common representation in which lead identity is defined by its endpoints, availability by the presence of an edge, and omission by its removal.
\end{abstract}

\begin{IEEEkeywords}
Electrocardiography, graph neural networks, lead configuration, zero-shot generalization, explainability.
\end{IEEEkeywords}

\section{Introduction}

\IEEEPARstart{E}{lectrocardiograms} (ECGs) are acquired in a variety of configurations, from standard 12-lead recordings to ambulatory monitors, handheld devices, wearables, and body-surface potential maps. These configurations differ in how they spatially sample the electrical activity of the heart, through variations in electrode number, placement, and reference potentials. Despite this heterogeneity, they represent different observations of the same underlying physiological phenomenon, with each lead measuring a difference in electrical potential between an electrode and another electrode or a reference. Yet, deep learning approaches to ECG interpretation largely treat different lead configurations as distinct learning problems. As artificial intelligence has substantially expanded the diagnostic utility of the standard 12-lead ECG to novel clinical endpoints~\cite{attia2019,poterucha2025echonext,wmanet2025}, a unified representation that accounts for differences in how cardiac electrical activity is observed could enable learning across recording configurations and extend these advances beyond the conventional 12-lead ECG.

Most ECG-AI models represent the ECG as a multichannel time series, with each channel corresponding to a predefined lead. While convenient for standard 12-lead ECGs, this representation ties the model to a fixed set of leads, limiting its flexibility when the number, location, or reference of the recorded leads varies. Graph neural networks (GNNs) offer an alternative, as they learn functions that operate on local graph neighborhoods, allowing the same learned parameters to be applied to graphs of varying sizes and structures. The challenge, then, is how to represent the ECG as a graph in a way that reflects the underlying physics of its measurements. Although several graph representations have been explored for ECG learning tasks, a recent systematic review by M\"uller \emph{et al.}~\cite{muller2026review} identified a lack of consensus on graph construction and highlighted the need for ``more tailored, physics informed graph construction.''

\begin{figure*}[t]
\centering
\includegraphics[width=\textwidth]{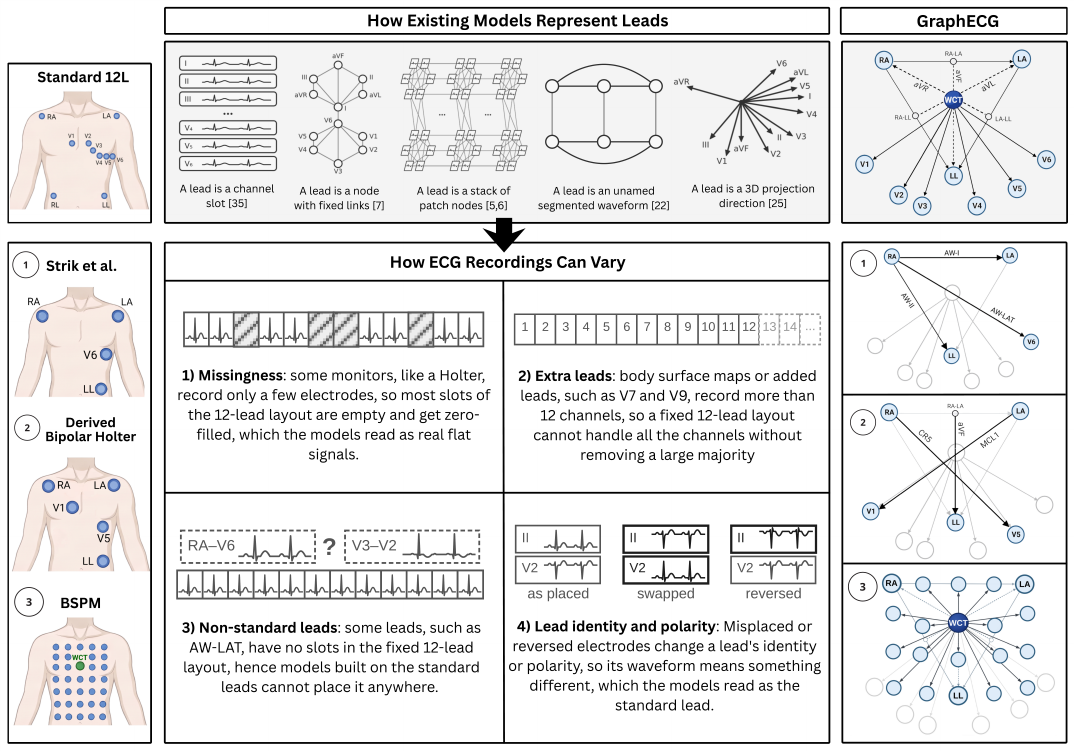}
\caption{Comparison of ECG representations and examples of acquisition variability. The right column illustrates acquisition graphs for the standard 12-lead ECG, the simulated watch and Holter configurations evaluated here, and a conceptual extension to body-surface potential mapping.}
\label{fig:hero}
\end{figure*}

Existing ECG GNNs typically represent the ECG with structures that do not explicitly reflect how the ECG was acquired, limiting their ability to naturally accommodate variations across recording configurations (Fig.~\ref{fig:hero})~\cite{maurer2026xgnn4mi,zhang2024strege,qiang2024convrgnn}. Here, we introduce GraphECG, a graph representation that represents physical electrodes and virtual references (e.g., the Wilson central terminal) as nodes and lead waveforms as directed edge features. This construction follows directly from the physical definition of an ECG lead as a difference in electrical potential. As a result, the graph structure is determined by the measurements themselves, rather than by a predefined or learned connectivity.

We investigate GraphECG, motivated by M\"uller \emph{et al.}'s~\cite{muller2026review} call for evaluation of ECG graph methods, across three dimensions encompassing performance, robustness, and interpretability:
\begin{enumerate}
\item \textbf{Diagnostic performance.} Can a GNN on this representation achieve competitive diagnostic performance on standard 12-lead ECGs?
\item \textbf{Zero-shot generalization.} How well does a model trained exclusively on standard 12-lead ECGs generalize to previously unseen lead configurations, including alternative reference--electrode pairs?
\item \textbf{Explainability.} Can the predictions of such a model be explained by evaluating it on acquisition subgraphs?
\end{enumerate}

Our preliminary conference study~\cite{ansari2026embc} introduced the electrode graph and evaluated structural heart disease detection on EchoNext against one reference model, using standard lead subsets, a derived nonstandard lead, and a wiring ablation. Here we extend the investigation to two additional clinical cohorts, three published graph comparators, re-referenced Holter and watch configurations, a 78k-parameter model, measurement-edge deletion for explanation, and multi-seed evaluation with correction for multiple comparisons.

\section{Related Work}

\subsection{Graph Representations of ECG Signals}

Multilead ECG graphs have commonly been constructed by treating each lead as a node and defining edges from anatomical relationships~\cite{qiang2024convrgnn,zhao2022ecgnn}, signal similarity~\cite{andayeshgar2022}, or learned dependencies~\cite{tang2023graphs4mer}. Other approaches, including ST-ReGE and xGNN4MI, represent temporal segments of each lead as nodes to model both spatial and temporal relationships~\cite{maurer2026xgnn4mi,zhang2024strege}. Knowledge-guided approaches incorporate clinical relationships into graph construction for infarct localization~\cite{guo2025kdggnn,guo2025kdgrl}. In each case, the graph describes relationships among ECG signals.

Physical measurement sites have also been used as graph nodes in ECG imaging~\cite{verardo2024}, while I-GraphECG represents cardiac conduction regions and relates them to recorded leads~\cite{zhao2026igraphecg}. A related edge-centric construction has been explored in bipolar electroencephalography: Yao \emph{et al.} represent electrodes as vertices and bipolar channels as edges before converting the resulting graph to a line graph for learning~\cite{yao2026}. Our approach instead performs message passing over electrode and reference states, using ECG lead waveforms as edge features. To our knowledge, this representation has not previously been investigated for ECG diagnosis apart from our preliminary conference work~\cite{ansari2026embc}.

\subsection{Learning Across Lead Configurations}

Reduced-lead ECG classification has been widely investigated, including in the 2021 PhysioNet/Computing in Cardiology Challenge~\cite{reyna2021willtwodo}. Approaches include zero-filling~\cite{nejedly2022} and masked representation learning~\cite{oh2022leadagnostic,na2024stmem}; linear reconstruction of alternative ECG views has also been studied~\cite{kors1990}. Variable-input architectures offer another approach, including models that use no lead identity and process only the recorded leads~\cite{coppola2026relay}.

ECG geometry has also been modeled explicitly. Electrocardio Panorama synthesizes ECG signals at specified viewing angles~\cite{chen2021panorama}, while PanLUNA and LVCG use geometric descriptions of lead direction or cardiac projections~\cite{zelic2026panluna,huang2026lvcg}. The acquisition graph instead specifies each measurement by its reference and exploring terminals, distinguishing measurements at the same electrode site with different references.

\subsection{ECG Explainability Through Measurement Ablation}

Existing ECG GNNs have used graph explanation methods to identify diagnostically important leads and interlead relationships. In particular, xGNN4MI uses GNNExplainer~\cite{ying2019gnnexplainer} to identify influential graph components for myocardial infarction localization~\cite{maurer2026xgnn4mi}. An acquisition graph permits a complementary approach: individual measurements can be removed directly, and the change in prediction can be used to quantify their contribution. We compare this straightforward form of lead ablation with GNNExplainer and integrated gradients~\cite{sundararajan2017ig}.

\section{Methods}

\subsection{GraphECG Representation}

Let $\boldsymbol{\phi}_P(t)\in\mathbb{R}^9$ denote the potentials at the three limb electrodes (RA, LA, LL) and six precordial electrode sites (V1--V6). Standard ECG leads are linear measurements of these potentials~\cite{malmivuo1995,krasteva2019}. The bipolar limb leads are differences between pairs of electrode potentials. The remaining leads use composite references: the Wilson central terminal (WCT) is the mean of the three limb potentials, and each augmented limb lead uses the mean of the other two limb potentials. For example,
\begin{align}
\phi_{\mathrm{WCT}}(t)&=\tfrac13\left[\phi_{\mathrm{RA}}(t)+\phi_{\mathrm{LA}}(t)+\phi_{\mathrm{LL}}(t)\right],\\
x_{\mathrm{V1}}(t)&=\phi_{\mathrm{V1}}(t)-\phi_{\mathrm{WCT}}(t),\\
x_{\mathrm{aVF}}(t)&=\phi_{\mathrm{LL}}(t)-\tfrac12\left[\phi_{\mathrm{RA}}(t)+\phi_{\mathrm{LA}}(t)\right].
\end{align}

\begin{figure*}[t]
\centering
\includegraphics[width=\textwidth]{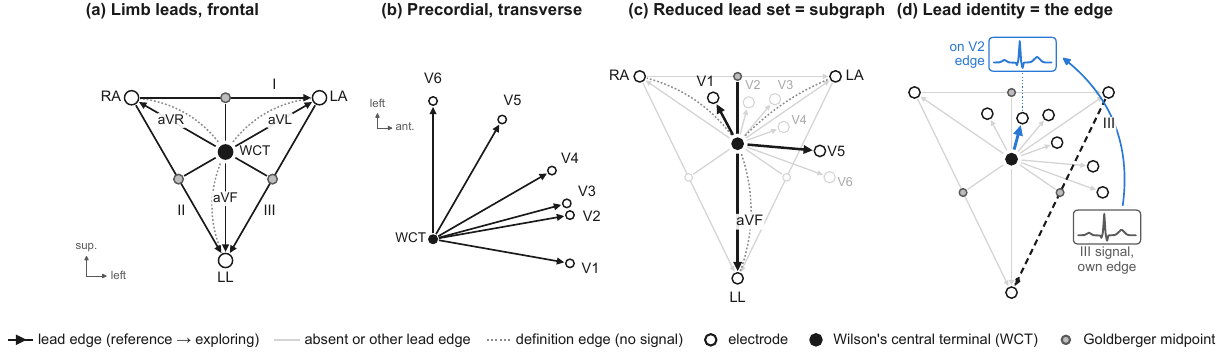}
\caption{Electrodes and reference terminals for (a) limb leads and (b) chest leads. In (c), solid arrows show the available measurements in a three-lead configuration. Panel (d) illustrates how assigning a waveform to a different measurement edge changes its acquisition identity.}
\label{fig:graph}
\end{figure*}

By introducing four vertices for these composite references, all standard lead measurements can be represented as directed edges on a common set of 13 vertices (Fig.~\ref{fig:graph}). Each edge from reference $i$ to exploring electrode $j$ carries the waveform
\begin{equation}
x_{ij}(t)=\phi_j(t)-\phi_i(t). \label{eq:edge}
\end{equation}
Equivalently, if $W$ maps physical electrode potentials to the four reference potentials and $B$ is the oriented incidence matrix of the measurement edges, the lead vector is
\begin{equation}
\mathbf{x}(t)=B^{\top}\begin{bmatrix} I\\ W\end{bmatrix}\boldsymbol{\phi}_P(t). \label{eq:incidence}
\end{equation}
This is the usual linear ECG measurement operator expressed on an augmented vertex domain. The representation separates the domain on which potentials are defined from the measurements that are observed. The potentials themselves need not be observed: the prediction network receives measured waveforms, not estimates of the electrode potentials.

Each measurement is encoded in both directions, with the negated waveform on the reverse edge. When a recorded lead uses a limb electrode, additional bidirectional, signal-free edges connect WCT to RA, LA, and LL. The Goldberger reference vertices have no corresponding definition edges.

Vertex features encode spatial information about electrode and reference locations. Although other spatial parameterizations are possible, we use nominal positions derived from previous panoramic ECG work~\cite{chen2021panorama}, independent of patient-specific torso geometry. Each vertex is identified by 29 features computed from its nominal position, consisting of real spherical harmonics through degree four and four radial features. The same 13 vertices and nominal coordinates are retained throughout the experiments. Lead omission removes the corresponding waveform edges, whereas alternative reference--electrode pairs introduce new waveform edges (Fig.~\ref{fig:graph}c,~d).

\subsection{Prediction Network}

To evaluate the representation, we use a prediction network with a shared waveform encoder, three message-passing layers, and a graph-level readout.

\subsubsection{Waveform Encoder}
Each directed waveform is encoded by a one-dimensional convolutional network with strided convolutions of widths 64 and 128, kernel sizes seven and five, and stride two, each followed by a residual block. The encoder uses batch normalization, Mish activations, and residual-block dropout of 0.1. A final convolution projects to 192 channels, followed by temporal average pooling to obtain an edge embedding $\mathbf{e}_{ij}$. Signal-free edges use a learned embedding instead.

\subsubsection{Message Passing}
A linear projection of the positional features initializes a 128-dimensional state at each vertex. At layer $k$, a message is computed from the states of the receiving and sending vertices and the embedding of the connecting edge. Incoming messages are summed to update the receiving state:
\begin{align}
\mathbf{m}_{j\to i}^{(k)}
  &=\mathrm{MLP}_{\mathrm{msg}}\!\left(\mathbf{h}_i^{(k)}\,\|\,\mathbf{h}_j^{(k)}\,\|\,\mathbf{e}_{ji}\right), \label{eq:msg}\\
\mathbf{s}_i^{(k)}
  &=\sum_{j:(j,i)\in\mathcal{E}}\mathbf{m}_{j\to i}^{(k)}, \label{eq:agg}\\
\mathbf{h}_i^{(k+1)}
  &=\mathrm{LN}\!\left[\mathbf{h}_i^{(k)}+\mathrm{MLP}_{\mathrm{upd}}\!\left(\mathbf{h}_i^{(k)}\,\|\,\mathbf{s}_i^{(k)}\right)\right]. \label{eq:upd}
\end{align}
Here $\mathcal{E}$ is the edge set of the input graph, $\|$ denotes concatenation, and LN denotes layer normalization. Each MLP has one hidden layer of width 256, Mish activation, and dropout of 0.1. The message generation~\eqref{eq:msg}, aggregation~\eqref{eq:agg}, and update~\eqref{eq:upd} functions are shared across the graph, so a change in the measurement edges does not require a change in the network.

\subsubsection{Readout}
The final vertex states are averaged and projected to 192 features. Mish activation and dropout of 0.5 precede the final linear classifier. For the structural heart disease task, seven tabular features (age, sex, atrial rate, ventricular rate, PR interval, QRS duration, and corrected QT interval [QTc]) are concatenated before the classifier. The network has approximately 1.21 million parameters, depending on the task, and was implemented in PyTorch and PyTorch Geometric~\cite{paszke2019pytorch,fey2019pyg}.

\subsubsection{Reduced-Width Model}
We additionally evaluated a narrower model, \textbf{GraphECG-78k}, with encoder widths of 16 and 32, 32-dimensional vertex states, MLP hidden widths of 64, and 48-dimensional edge and graph embeddings. The five-output model has 77,605 parameters.

\subsection{Datasets and Prediction Tasks}

ECG GNN studies have predominantly focused on arrhythmia classification~\cite{muller2026review}. To investigate the representation beyond rhythm disorders, we selected three diagnostic tasks: myocardial infarction (MI) on PTB-XL~\cite{wagner2020ptbxl}, structural heart disease (SHD) on EchoNext v1.1.0~\cite{poterucha2025echonext,echonext2025data,hughes2026echonextmini}, and wall-motion abnormality (WMA) on the Stanford ECG--echocardiogram cohort~\cite{wmanet2025}. The PTB-XL model was trained on the five diagnostic superclasses, with its infarction output used for the MI endpoint. Test prevalences were 26\%, 42.6\%, and 11.2\%, respectively.

For infarct localization, we used the PTB-XL cohort of Maurer \emph{et al.}~\cite{maurer2026xgnn4mi}, comprising anteroseptal infarction, inferior infarction, and normal ECGs. The normal group was matched by age and sex to the inferior infarction group.

Table~\ref{tab:datasets} summarizes the patient-disjoint splits. Both PTB-XL cohorts used folds 1--8 for training, fold 9 for validation, and fold 10 for testing~\cite{strodthoff2021}. Superclass labels followed the diagnostic statement mapping of PTB-XL~\cite{wagner2020ptbxl}. We used the published EchoNext and Stanford splits and labels: SHD denoted moderate or greater structural heart disease~\cite{poterucha2025echonext}, and WMA an abnormality in any left ventricular region~\cite{wmanet2025}. The Stanford cohort was analyzed under institutional review board protocol 41045. PTB-XL recordings (10 s) were resampled from 500 to 250 Hz and used in millivolts without filtering or amplitude normalization, and EchoNext recordings (10 s) were used at the distributed sampling frequency of 250 Hz, including the dataset authors' filtering and normalization~\cite{hughes2026echonextmini}. For Stanford, the first five seconds of each 500-Hz recording were detrended as in~\cite{wmanet2025}, without its per-ECG amplitude scaling, and leads III, aVR, aVL, and aVF were derived from leads I and II. Every input therefore contained 2,500 samples per lead.

\begin{table}[!t]
\caption{Cohort Sizes by Split}
\label{tab:datasets}
\centering
\footnotesize
\setlength{\tabcolsep}{2.5pt}
\renewcommand{\arraystretch}{1.13}
\begin{tabular}{@{}p{0.32\columnwidth}rrr@{}}
\toprule
Cohort & Training & Validation & Test \\
\midrule
PTB-XL superclasses & 17,084 (14,823) & 2,146 (1,917) & 2,158 (1,877) \\
PTB-XL localization & 2,795 (2,584) & 670 (623) & 683 (608) \\
EchoNext & 72,475 (26,218) & 4,626 (4,626) & 5,442 (5,442) \\
Stanford WMA & 25,873 (24,654) & 3,482 (3,482) & 7,073 (7,073) \\
\bottomrule
\end{tabular}
\par\smallskip
\begin{minipage}{\columnwidth}
Counts are ECGs (patients).
\end{minipage}
\end{table}

\subsection{Training and Comparison Models}

GraphECG was trained from scratch exclusively on intact 12-lead ECGs, without lead masking or lead-set augmentation. We used AdamW~\cite{loshchilov2019adamw} with a learning rate of $10^{-4}$, batch size 32, weight decay 0.01, a cosine schedule after one warm-up epoch, and gradient clipping at 1.0. Binary cross-entropy was used for binary and multilabel tasks and cross-entropy for infarct localization. Training was capped at 60 epochs for PTB-XL and 30 epochs for EchoNext and Stanford, with early stopping on validation AUROC (patience of three epochs after a minimum of five). GraphECG-78k used a learning rate of $10^{-3}$ because the lower rate resulted in early stopping at low validation AUROC. Models fitted in this study were trained with three random seeds.

The graph comparators were xGNN4MI~\cite{maurer2026xgnn4mi}, trained using the released code, and reimplementations of ST-ReGE~\cite{zhang2024strege} and Conv-RGNN~\cite{qiang2024convrgnn}. Published optimizer settings were used where reported; ST-ReGE followed the xGNN4MI training protocol, and Conv-RGNN used the validation stopping rule described above. The dataset reference models were xresnet1d50 for PTB-XL~\cite{strodthoff2021}, EchoNext-Mini for EchoNext~\cite{hughes2026echonextmini}, and WMA-Net for Stanford~\cite{wmanet2025}. We used released weights for the first two and internally available weights from three training runs for WMA-Net, which has no public release. For the explanation study, we used the released xGNN4MI infarct localization model, trained on PTB-XL folds 1--9.

\section{Evaluation}

\subsection{Diagnostic Performance on Standard 12-Lead ECGs}

We compared GraphECG and GraphECG-78k with the graph and dataset reference models on the MI, SHD, and WMA endpoints. For PTB-XL, we additionally evaluated each of the five diagnostic superclass outputs and calculated the unweighted macro AUROC.

\subsection{Zero-Shot Generalization to Alternative Lead Configurations}

To investigate zero-shot generalization to alternative lead configurations, we froze the network weights of each model trained for the 12-lead diagnostic tasks. We then evaluated four principal alternative lead configurations (Table~\ref{tab:leadsets}). The simulated handheld and telemetry configurations retain the six limb leads and the six limb leads plus V1, respectively. The simulated Holter and watch configurations additionally contain measurements with references not used for those chest sites during training:
\begin{align}
x_{\mathrm{RA}\to\mathrm{V6}}&=x_{\mathrm{V6}}+\tfrac13\left(x_{\mathrm{I}}+x_{\mathrm{II}}\right),\\
x_{\mathrm{RA}\to\mathrm{V5}}&=x_{\mathrm{V5}}+\tfrac13\left(x_{\mathrm{I}}+x_{\mathrm{II}}\right),\\
x_{\mathrm{LA}\to\mathrm{V1}}&=x_{\mathrm{V1}}-\tfrac13\left(2x_{\mathrm{I}}-x_{\mathrm{II}}\right).
\end{align}

The Holter configuration approximates subclavicular electrode sites using limb electrodes; the watch configuration follows the three recording positions described by Strik \emph{et al.}~\cite{strik2020watch}. Because no model was retrained or configured specifically for these configurations, two different procedures were required at inference time. For GraphECG, unobserved measurement edges were omitted and re-referenced waveforms (e.g., LA$\to$V1) were assigned to their corresponding electrode nodes in the graph (e.g., LA and V1). For the fixed-layout comparators, we zero-filled absent channels and assigned re-referenced waveforms to the closest corresponding channel (e.g., the LA$\to$V1 waveform was mapped to the channel of lead V1).

\begin{table}[!t]
\caption{Lead Configurations Used for Evaluation}
\label{tab:leadsets}
\centering
\footnotesize
\setlength{\tabcolsep}{4pt}
\renewcommand{\arraystretch}{1.13}
\begin{tabular}{@{}lp{0.49\columnwidth}@{}}
\toprule
Configuration & Leads \\
\midrule
Standard ECG & All 12 leads \\
Handheld & Six limb leads \\
Telemetry & Six limb leads and V1 \\
Holter & LA$\to$V1, RA$\to$V5, aVF \\
Watch, three positions & I, II, RA$\to$V6 \\
\bottomrule
\end{tabular}
\end{table}

\subsection{Explanation by Measurement-Edge Deletion}

For each correctly classified infarct, we removed one lead at a time by deleting its two directed waveform edges while retaining the remaining graph, including the WCT definition edges. For true class $c$, the attribution of lead $\ell$ was defined as
\begin{equation}
a_\ell(G,c)=\log p_\theta(c\mid G)-\log p_\theta(c\mid G\setminus E_\ell), \label{eq:deletion}
\end{equation}
where $E_\ell$ denotes the two directed waveform edges associated with lead $\ell$. A positive attribution indicates that withholding the measurement reduces the probability assigned to the correct class. In xGNN4MI, we performed the corresponding analysis by zeroing each lead waveform.

For comparison, we followed the GNNExplainer-based explanation procedure of Maurer \emph{et al.}~\cite{maurer2026xgnn4mi}, adapting it to the measurement-edge structure of GraphECG. We also applied integrated gradients~\cite{sundararajan2017ig} to the same GraphECG models and recordings using a zero-waveform baseline and 32 integration steps. For xGNN4MI, we aggregated the authors' released GNNExplainer node importance scores by lead. Anatomical concordance was quantified as the proportion of positive attribution assigned to clinically expected lead territories: V1--V4 for anteroseptal infarction and II, III, and aVF for inferior infarction. Uniform attribution across the 12 leads would yield proportions of 33.3\% and 25.0\%, respectively.

\subsection{Statistical Analysis}

We report AUROC with 95\% percentile intervals from 10,000 hierarchical bootstrap draws over patients and then seeds~\cite{efron1993bootstrap}. Models evaluated using released weights contributed one checkpoint. Model differences were calculated on the same resampled patients, with two-sided bootstrap $p$-values using an add-one correction on the smaller tail of the paired differences~\cite{davison1997bootstrap}. Holm correction~\cite{holm1979} was applied separately for each endpoint across four comparators and five configurations (20 tests). Comparisons between GraphECG and GraphECG-78k formed a separate family of five tests per endpoint. For the PTB-XL superclasses and macro AUROC, comparator tests were corrected within each outcome; width comparisons were evaluated separately.

\section{Results}

\subsection{Standard 12-Lead Diagnostic Performance}

\begin{figure*}[t]
\centering
\includegraphics[width=\textwidth]{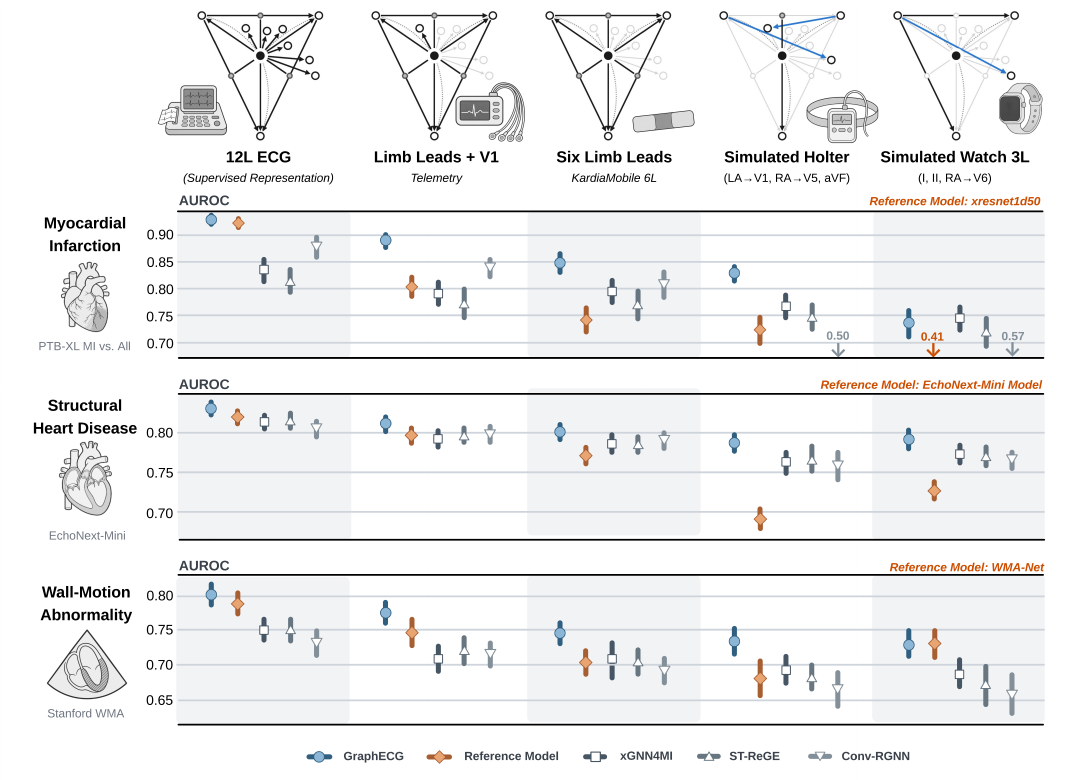}
\caption{Test AUROC for myocardial infarction (PTB-XL), structural heart disease (EchoNext),
and wall-motion abnormality (Stanford). The graph above each column shows the input leads.
Blue arrows on the graphs indicate leads with changed references. Bars are 95\% bootstrap
intervals. Arrows beside plotted scores mark values below the axis range.}
\label{fig:endpoints}
\end{figure*}

GraphECG achieved AUROCs of 0.928 (95\% CI, 0.916--0.940), 0.831 (0.820--0.842), and 0.801 (0.784--0.817) for MI, SHD, and WMA, respectively (Fig.~\ref{fig:endpoints}). All nine comparisons with the three ECG GNNs favored GraphECG after correction (adjusted $p=0.004$ each). Its AUROC was also higher than EchoNext-Mini for SHD (0.820; adjusted $p=0.004$); differences from the reference models for MI and WMA were not statistically significant.

Across the five PTB-XL diagnostic superclasses, GraphECG achieved a macro AUROC of 0.916 (95\% CI, 0.907--0.924), exceeding xGNN4MI (0.875), ST-ReGE (0.862), and Conv-RGNN (0.886), but below xresnet1d50 (0.926; Table~\ref{tab:superclass}). The reference model had higher AUROC for ST--T change, conduction disturbance, and hypertrophy after correction.

GraphECG-78k achieved AUROCs of 0.933, 0.831, and 0.778 for MI, SHD, and WMA, with no statistically significant difference from the full-width model at the three 12-lead endpoints. Its PTB-XL macro AUROC was 0.922.

\begin{table}[!t]
\caption{PTB-XL Superclass AUROC at 12 Leads}
\label{tab:superclass}
\centering
\footnotesize
\setlength{\tabcolsep}{2.2pt}
\renewcommand{\arraystretch}{1.13}
\begin{tabular}{@{}lrrrrrr@{}}
\toprule
Model & NORM & MI & STTC & CD & HYP & Macro \\
\midrule
GraphECG & .945 & .928 & .926 & .892 & .888 & .916 \\
GraphECG-78k & .948 & \textbf{.933} & .933 & .906 & .891 & .922 \\
xGNN4MI & .913 & .836 & .913 & .847 & .865 & .875 \\
ST-ReGE & .904 & .815 & .901 & .831 & .858 & .862 \\
Conv-RGNN & .921 & .878 & .913 & .873 & .846 & .886 \\
xresnet1d50 & \textbf{.949} & .923 & \textbf{.935} & \textbf{.913} & \textbf{.908} & \textbf{.926} \\
\bottomrule
\end{tabular}
\par\smallskip
\begin{minipage}{\columnwidth}
NORM: normal. MI: myocardial infarction. STTC: ST--T change. CD: conduction disturbance.
HYP: hypertrophy.
\end{minipage}
\end{table}

\subsection{Zero-Shot Generalization}

GraphECG retained useful discrimination across the simulated configurations without retraining (Fig.~\ref{fig:endpoints}). For telemetry, handheld, and Holter inputs, it exceeded all four comparators across all three tasks (36 comparisons; adjusted $p\leq 0.027$). AUROCs on these three configurations ranged from 0.831 to 0.890 for MI, 0.787 to 0.811 for SHD, and 0.734 to 0.775 for WMA. Relative to its 12-lead AUROC, GraphECG retained 89--96\% of its discrimination for MI, 95--98\% for SHD, and 92--97\% for WMA on these configurations.

The watch configuration presented a greater challenge for MI, for which GraphECG's AUROC fell to 0.738 (79\% of its 12-lead AUROC) and did not differ significantly from xGNN4MI or ST-ReGE. For SHD, GraphECG achieved 0.792 (95\%), exceeding all four comparators, while for WMA its AUROC of 0.729 (91\%) exceeded the three graph comparators but did not differ significantly from WMA-Net (0.731).

The smaller GraphECG-78k model also generalized across configurations and achieved higher AUROC than the full-width model on the simulated watch input for MI (0.765 versus 0.738; adjusted $p=0.008$) and SHD (0.807 versus 0.792; adjusted $p=0.022$).

\begin{figure*}[t]
\centering
\includegraphics[width=\textwidth]{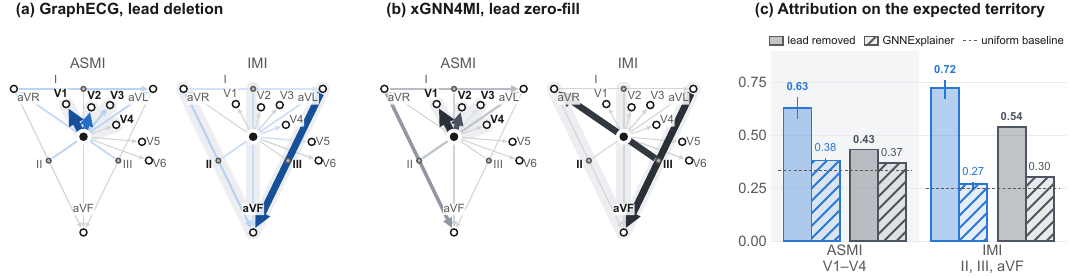}
\caption{Lead attribution for correctly classified anteroseptal (ASMI) and inferior (IMI)
infarcts, with thicker edges indicating a higher share of attribution. The maps show (a) lead deletion for GraphECG and (b) lead zero-filling for
xGNN4MI. Edge width and color are scaled within each map. Panel (c) shows the share of
positive attribution in the shaded lead group. Striped bars show GNNExplainer attributions}
\label{fig:explain}
\end{figure*}

\subsection{Measurement-Level Explanation}

For infarct localization, macro AUROC was 0.943 for GraphECG and 0.918 for the released xGNN4MI model. Lead deletion on GraphECG concentrated positive attribution on the clinically expected lead territories, with shares of 63\% for anteroseptal and 72\% for inferior infarction (Fig.~\ref{fig:explain}). GNNExplainer applied to the same models yielded 38\% and 27\%, respectively, compared with uniform baselines of 33\% and 25\%. Integrated gradients assigned 65--80\% across seeds to the anteroseptal territory and 31--47\% to the inferior territory.

For xGNN4MI, zeroing individual leads yielded shares of 43\% and 54\% in the two territories, while the authors' released GNNExplainer attributions yielded 37\% and 30\%. Thus, direct measurement removal showed greater anatomical concordance than GNNExplainer for both models.

\section{Discussion}
Our findings suggest that constructing the ECG graph according to the physical relationships underlying its measurements need not come at the expense of diagnostic performance. Competitive performance was achieved across three clinical tasks, much of which was retained with a substantially smaller network.

The simulated Holter and smartwatch configurations introduced reference–electrode pairs not encountered during training. The extent of generalization varied across clinical tasks, which was not entirely unexpected, as the diagnostic utility of a recording depends on how cardiac electrical activity is sampled rather than simply the number of leads available. These findings motivate further investigation into whether learning can exploit the common structure underlying different ECG observations without requiring exposure to each recording configuration during training.

The explainability results illustrate a further implication of defining the graph through its measurements. Since each edge corresponds to an ECG lead, its removal has a direct physical interpretation. However, given the linear dependencies among ECG leads, the resulting attribution reflects the sensitivity of a prediction to the availability of a measurement rather than its independent physiological information.

As with any scientific investigation, the findings of this study are best understood in light of its limitations and what remains to be investigated. Our comparisons do not isolate the contribution of the representation from that of the network architecture and training procedure. Furthermore, the simulated configurations do not account for device-specific signal characteristics or variations in electrode placement. The positional features were derived from fixed nominal coordinates, and the network did not explicitly enforce the algebraic relationships among leads. Finally, anatomical concordance alone does not establish explanation fidelity or clinical utility, particularly when the network has not been trained on lead-deleted or masked graphs.

\section{Conclusion}

We introduced GraphECG, an electrode-based representation of the ECG that follows directly from the physical definition of its measurements. A GNN operating on this representation achieved competitive diagnostic performance across three clinical tasks, exhibited zero-shot generalization to simulated reduced and re-referenced lead configurations, and yielded measurement-level explanations that corresponded to clinically expected infarct territories.

GraphECG provides a common representation for ECG recordings that differ in electrode number, placement, and reference potentials. This is particularly relevant as ECG-AI applications extend from the standard 12-lead ECG to ambulatory monitors, handheld devices, and wearables. Conversely, recordings with broader spatial coverage, such as body-surface potential maps, could be accommodated within the same representation. GraphECG thus provides a basis for investigating how diagnostic learning depends on the spatial sampling of cardiac electrical activity and for extending learning across acquisition configurations without redefining the underlying representation.

\section*{Code Availability}

The graph builder, both GraphECG model sizes, and inference examples are available in the
GraphECG GitHub repository (\url{https://github.com/Rayansari/GraphECG}).

\section*{Acknowledgment}

We thank Mohamed Musa and Shafin Khan for early discussions regarding the electrode graph representation. R.A., S.B., and A.J.R. report intellectual property rights from Stanford University. A.J.R. also reports consulting fees from or equity in WearLinq Inc., YorLabs Inc., and EBR Systems. The remaining authors report no conflicts. T.P.C. is supported by the National Institutes of Health (NIH; 1U01DK140939). S.B. is supported by the American Heart Association (AHA) (25POST1361932). A.J.R. is supported by the NIH (K23 HL166977) and AHA (23CDA933663).

OpenAI's GPT-Image helped create the heart and device icons in Fig.~3 and restyle icons in the middle panel of Fig.~1. Anthropic's Fable 5 assisted in converting graph-construction code into a script that rendered the SVG graphs in Fig.~2 and assisted with Python plot code for Fig.~3. Opus 5 helped review the authors' use of the xGNN4MI codebase and assisted in structuring the public GraphECG code release for ease of reproducibility. 

\bibliographystyle{IEEEtran}
\bibliography{references}

\end{document}